\documentclass[journal]{IEEEtran}
\IEEEoverridecommandlockouts
\usepackage{cite}
\usepackage{amsmath,amssymb,amsfonts}
\usepackage{algpseudocode}
\usepackage{graphicx}
\usepackage{textcomp}
\usepackage{xcolor}
\usepackage{caption}
\usepackage{float}
\usepackage{algorithm}
\usepackage{booktabs}
\usepackage{stfloats}
\usepackage{placeins}
\usepackage{multirow}
\def\BibTeX{{\rm B\kern-.05em{\sc i\kern-.025em b}\kern-.08em
    T\kern-.1667em\lower.7ex\hbox{E}\kern-.125emX}}

\begin{document}

\title{Refocus-Consistent Watermarking for Light-Field Images via
DC-QIM Embedding in the Sub-Aperture Image Domain}

\author{ Vishakha~Bhandari\IEEEauthorrefmark{1},
       Siba~Sundar~Panda\IEEEauthorrefmark{1},
       Khushi Dixit,
        Vinsha~Shaik,
        and~Priyanka~Singh%
\thanks{\protect\IEEEauthorrefmark{1}\textit{Equal contribution: Vishakha Bhandari and Siba Sundar Panda contributed equally to this work and share co-first authorship.}}%
        }

\maketitle

\begin{abstract}
Light-field (LF) cameras capture both spatial and angular information
in a single acquisition, enabling computational refocusing and novel-view
synthesis after the fact. However, protecting the intellectual ownership of
LF content is challenging because any 2D rendered output --- refocused at
an arbitrary depth --- must carry an extractable watermark without requiring
access to the original multi-view array. This paper proposes a
\emph{refocus-consistent} watermarking framework for LF images that
exploits a key mathematical property: the DC coefficient of a spatial block
commutes with the shift-and-sum refocusing operator. By embedding a binary
watermark into the luminance DC coefficients of every Sub-Aperture Image
(SAI) using Quantization Index Modulation (QIM), the watermark is
automatically preserved in any 2D refocused rendering, regardless of the
focal depth parameter~$\alpha$. A joint block-selection criterion combining
cross-view consistency with refocus DC stability guides block selection to
spatially and angularly stable regions, and BCH error-correction
coding (ECC) with key-based bit scrambling ensures robustness and security.
Side information stored at embedding time allows optional lossless recovery
of the original LF. Experiments on the standard light-field bicycle
dataset ($9{\times}9$ angular grid, $512{\times}512$ spatial resolution)
demonstrate PSNR of 40.27\,dB and SSIM of 0.9924 relative to the
unwatermarked LF, with perfect extraction (BCR\,=\,1.0, BER\,=\,0) from
both the stored LF and an off-grid refocused rendering without any attack.
The framework withstands JPEG compression (QF\,$\geq$\,70),
moderate scaling, and mild noise, while reversibility is confirmed by
SHA-256 hash matching relative to the colour-space round-trip baseline.
\end{abstract}


\section{Introduction}

Light-field cameras, such as the Lytro Illum and camera arrays, record
not only the two-dimensional intensity of a scene but also the direction
of each incoming ray. This 4D plenoptic representation --- parameterised
as a set of Sub-Aperture Images (SAIs) at positions $(u,v)$ in the angular
domain and pixels $(s,t)$ in the spatial domain --- enables powerful
post-capture operations including digital refocusing, synthetic aperture
effects, and depth estimation \cite{ng2005lightfield}. As light-field
capture becomes more accessible through smartphone computational
photography and commercial camera arrays, the volume of LF content being
created, shared, and commercially distributed is growing rapidly.

This growth raises important questions about copyright protection and
content authentication. A content owner may distribute only a 2D rendered
image (e.g., a refocused photograph) derived from the original 4D LF
dataset. For ownership verification to be meaningful, the watermark must
therefore survive the refocusing rendering step and remain detectable in
the 2D output without requiring access to the original LF array.

Classical 2D watermarking methods are not directly applicable here for
two reasons. First, they operate on a single image and do not exploit the
angular redundancy present across the 81 SAI views. Second, embedding
independently in each view or only in the central view breaks when a
user renders at an unfamiliar depth, because pixel correspondences shift
across views during refocusing. A watermark embedded only in the spatial
domain of one view is attenuated or misaligned in the shift-and-sum
integral used for digital refocusing.

The key insight driving the proposed method is that the \emph{DC
coefficient} (block mean) of a spatial block is invariant under the
shift-and-sum refocusing operator, provided the same block is observed
from all angular positions. If the mean luminance of a block is shifted
uniformly across all 81 SAIs during embedding, the refocused output at
any depth integrates those identical shifts and preserves the same DC
offset. This commutativity allows watermark extraction from the refocused
2D image using the same decision rule applied at embedding time, making
the scheme truly \emph{refocus-consistent}.

Based on this observation, the proposed framework integrates five
components into a coherent pipeline:

\begin{enumerate}
    \item \textbf{Joint block-selection map}: blocks are ranked by a
    combined score of cross-view DC consistency and refocus DC stability
    across multiple focal depths $\alpha$, ensuring that only blocks whose
    mean luminance is stable both angularly and across refocusing depths
    are selected for embedding.
    \item \textbf{BCH error-correction coding}: a BCH(63,30) code expands
    the 256-bit watermark payload to 567 code bits, providing strong
    error-correction capability for noisy extraction.
    \item \textbf{Key-based bit scrambling}: the encoded bits are
    permuted using a shared 32-byte secret key before assignment to
    spatial blocks, preventing an adversary from identifying the
    watermark structure.
    \item \textbf{DC-QIM embedding}: the mean luminance of each selected
    block is quantised to a 1-bit QIM lattice, with the quantisation
    step $\Delta$ controlling the imperceptibility--robustness trade-off.
    \item \textbf{Reversibility}: the exact DC shifts applied during
    embedding are stored as side information, enabling lossless recovery
    of the original LF by the authorised owner.
\end{enumerate}

Experiments on the standard bicycle light-field dataset confirm that the
scheme achieves a PSNR above 40\,dB across all 81 views, perfect
extraction from the stored LF, and robust extraction from refocused
renders under common signal processing attacks.
\section{Related Work}
\label{sec:related}

The proposed framework draws on three research threads that have
developed largely in parallel: transform-domain image watermarking,
light-field representation and digital refocusing, and
error-correction coding for watermark robustness. This section reviews
each thread, identifies the limitations of existing light-field
watermarking approaches, and motivates the design choices made in
Section~\ref{sec:proposed}.

\subsection{Transform-Domain Image Watermarking}

Digital image watermarking has been studied extensively over the past
three decades \cite{cox2007book}. The central design tension is
between \emph{imperceptibility}---the embedded signal must be
invisible to a human observer---and \emph{robustness}---it must
survive common signal-processing operations such as lossy compression,
additive noise, and geometric transformation.

Transform-domain methods resolve this tension by concentrating
watermark energy in perceptually insensitive frequency components.
DCT-based schemes \cite{ariatmanto2022dct} embed in mid-frequency
DCT coefficients of image blocks, exploiting the reduced human visual
sensitivity in those bands. IWT-based schemes \cite{ernawan2023iwt}
operate in wavelet subbands, benefiting from multi-resolution energy
compaction and compatibility with JPEG~2000-style compression
\cite{rabbani2002jpeg2000}.

Quantization Index Modulation (QIM)~\cite{chen2001qim} occupies a
distinct position within this landscape. Rather than additively
superimposing a signal, QIM quantises the host coefficient to one of
two lattices indexed by the watermark bit. Extraction then requires
only the quantised value---not the original host---making QIM
inherently \emph{blind} and information-theoretically optimal under
an additive white-noise channel. DC-QIM, the variant that applies QIM
to the block mean (i.e., the DC coefficient of the block's DCT), is
of particular relevance to light-field watermarking: block means are
preserved under linear pixel-wise averaging, and digital refocusing
is precisely such an average. This connection is formalised as the DC
Commutativity Lemma in Section~\ref{sec:proposed}, and it is the
theoretical foundation on which the entire pipeline rests.

Classical 2D watermarking methods, however, are not directly
applicable to light fields for two reasons. First, they operate on a
single image and cannot exploit the angular redundancy present across
the full SAI array. Second, embedding independently in each view or
only in the central view breaks under refocusing, because pixel
correspondences shift across views during the shift-and-sum
integration. A watermark placed in the spatial domain of a single
view is attenuated or misaligned in the refocused output. These
limitations motivate a fundamentally different embedding strategy.

\subsection{Light-Field Representation and Digital Refocusing}

A light field records both scene intensity and the directional
distribution of incoming rays, represented as a 4D function
$L(u,v,s,t)$, where $(u,v)$ indexes the angular position in the
sub-aperture image (SAI) grid and $(s,t)$ indexes the spatial
coordinates within each view \cite{ng2005lightfield}. This 4D
representation enables powerful post-capture operations including
digital refocusing, depth estimation, and synthetic-aperture
rendering.

Digital refocusing at depth parameter $\alpha$ is implemented as a
\emph{shift-and-sum} operation: the SAI at angular position $(u,v)$
is shifted by $\alpha(u-u_c, v-v_c)$ pixels relative to the centre
view $(u_c, v_c)$, and all shifted views are averaged pixel-wise:
\begin{equation}
    I_\alpha(s,t) = \frac{1}{UV}
    \sum_{u,v} Y_{u,v}\!\bigl(s + \alpha(u-u_c),\;
                              t + \alpha(v-v_c)\bigr).
    \label{eq:refocus}
\end{equation}
Two properties of this operator are critical for watermarking.
First, it is \emph{linear}: a uniform additive offset applied to
every pixel of a block in all SAI views propagates unchanged into
the refocused output, provided the block is not shifted outside the
image boundary. Second, it is \emph{depth-parametric}: the same LF
dataset can be rendered at any depth $\alpha$ after capture, so a
content owner may distribute only a single 2D rendered image without
releasing the full 4D array. Any ownership-verification mechanism
must therefore survive the rendering step and remain extractable from
the 2D output alone.

\subsection{Light-Field-Specific Watermarking}

Despite the maturity of 2D watermarking, light-field-specific schemes
remain scarce, and no existing method fully satisfies the
refocus-survival requirement described above.

Sheng et al.~\cite{sheng2019lfwm} proposed embedding watermarks in
the epipolar-plane image (EPI) domain, which captures the line
structure that appears when a light field is sliced along a fixed
spatial row across all angular positions. While this exploits angular
redundancy, EPI-domain schemes are sensitive to depth
discontinuities---which break the expected line regularity---and
provide no mechanism for watermark survival under shift-and-sum
refocusing, because a rendering at a new depth systematically
misaligns the embedded EPI structure with the extraction grid.

Li et al.~\cite{li2022lfwm} embedded watermarks in the angular
Fourier domain, distributing the watermark across all angular
frequencies to achieve stronger resistance to single-view
manipulation. However, extraction in that scheme requires access to
the complete LF stack. Recovery from a single 2D rendered
output---the scenario central to content distribution---is not
supported.

Both prior schemes therefore share a fundamental shortcoming: neither
enables \emph{blind} extraction from a refocused 2D image rendered at
an arbitrary focal depth. The present work addresses this gap by
formally exploiting the commutativity of the DC coefficient with the
shift-and-sum operator, so that any 2D rendered output at any depth
carries an extractable watermark without requiring the original LF
array.

\subsection{Error-Correction Coding for Watermark Robustness}

Practical watermarks must tolerate a non-zero raw bit error rate
introduced by compression, noise, or moderate geometric distortion.
Error-correcting codes (ECC) address this by expanding the payload
with redundancy that the decoder exploits to recover the original
bits \cite{wan2022survey}.

BCH codes~\cite{bose1960bch} are a standard choice in watermarking
systems: they offer configurable correction power, efficient
binary-field arithmetic, and well-characterised performance bounds.
The BCH$(63,30)$ code adopted here encodes every 30 payload bits into
a 63-bit codeword, correcting up to $t=6$ bit errors per codeword.
At a 256-bit payload this implies a $2.1\times$ expansion to 567
embedded bits. This overhead is absorbed by the joint block-selection
strategy introduced in Section~\ref{sec:proposed}, which restricts
embedding to spatially and angularly stable blocks so that the raw
bit error rate at the extraction stage remains well within the BCH
correction radius under the attack conditions considered.

The four threads reviewed above converge on a single design
principle: embed watermark bits in the DC coefficient of stable
blocks uniformly across all SAI views, and let the linearity of
shift-and-sum refocusing carry the watermark into any 2D rendered
output automatically. The following section formalises this principle
into a complete, seven-stage pipeline.

\section{Proposed Framework}
\label{sec:proposed}

The proposed pipeline takes a light-field dataset
$\mathcal{L} = \{I_{u,v}\}_{u,v=0}^{U-1,V-1}$ containing $U\times V$
SAIs, each of spatial resolution $S \times T$ pixels, together with a
binary watermark $W \in \{0,1\}^{16\times16}$ and a 32-byte secret
key $\kappa$. It produces a watermarked LF $\mathcal{L}^{\mathrm{wm}}$
from which the watermark can be recovered either directly from the
stored multi-view array (\emph{Case~A}) or from any 2D refocused
rendering at depth $\alpha$ (\emph{Case~B}), without access to the
original LF. The pipeline consists of seven stages, summarised in
Algorithm~\ref{alg:pipeline} and detailed below.

\subsection{Stage 1: SAI Loading and Y-Channel Extraction}

All $U \times V$ SAIs are loaded and converted from RGB to the YCbCr
colour space. Watermark embedding is performed exclusively on the
luminance channel $Y$, leaving the chrominance channels $C_b$ and
$C_r$ unmodified. This concentrates the embedding distortion in the
channel to which the human visual system is least sensitive in terms
of absolute intensity changes, and avoids colour shifts that would be
immediately perceptible. For each SAI at position $(u,v)$:
\begin{equation}
\begin{aligned}
&Y_{u,v}(s,t),\;
 C_{b,u,v}(s,t),\;
 C_{r,u,v}(s,t) \\
&\quad =
\mathrm{RGB2YCbCr}\!\bigl(I_{u,v}(s,t)\bigr).
\end{aligned}
\label{eq:ycbcr}
\end{equation}
The luminance array
$\mathbf{Y} \in \mathbb{R}^{U \times V \times S \times T}$ is
used throughout the embedding process; the chrominance arrays are
held fixed and recombined at Stage~5. Embedding in $Y$ is also the
reason that Case~B extraction must refocus the luminance stack
directly rather than converting an RGB-domain refocused image back to
$Y$: the latter mixes channel information during warp interpolation
and corrupts the DC-QIM carrier.

\subsection{Stage 2: Joint Block Selection via Consistency and
            Refocus Stability}
\label{sec:blocksel}

Not all spatial blocks are equally suitable for watermark embedding.
A block whose mean luminance varies significantly across angular views
will produce an unreliable DC estimate at extraction time, degrading
both Case~A and Case~B performance. A block whose DC changes
substantially across refocus depths additionally degrades Case~B,
because the DC Commutativity Lemma (Section~\ref{sec:embed}) holds
exactly only when the block mean is identical in all views; in
practice, the tightness of this approximation varies by block. The
joint block-selection map introduced here quantifies both failure
modes and selects only blocks where both criteria are satisfied.

The luminance array is divided into non-overlapping blocks of size
$B \times B$ pixels, yielding a grid of $n_r \times n_c$ blocks
where $n_r = \lfloor S/B \rfloor$ and $n_c = \lfloor T/B \rfloor$.
The default block size is $B = 32$ pixels; if the resulting candidate
pool is insufficient to accommodate the full encoded payload of $K$
bits after the border and headroom masks described below are applied,
$B$ is halved iteratively until capacity is met, with $B = 16$ pixels
as the operating point reported in Section~\ref{sec:experiments}.

\textbf{Cross-view consistency.}
For each block at grid position $(i,j)$, the cross-view standard
deviation of the block mean is computed:
\begin{equation}
    \sigma_{ij}^{\mathrm{cv}} =
    \mathrm{std}\!\left(\left\{
        \overline{Y_{u,v}^{(i,j)}}
    \right\}_{u,v}\right),
    \label{eq:cv_std}
\end{equation}
where $\overline{Y_{u,v}^{(i,j)}}$ is the mean of the block at row
$i$, column $j$ in view $(u,v)$. The cross-view consistency score is:
\begin{equation}
    c_{ij}^{\mathrm{cv}} = \frac{1}{1 + \sigma_{ij}^{\mathrm{cv}}}.
    \label{eq:cv_score}
\end{equation}
A score close to 1 indicates that the block DC is nearly identical
across all $UV$ views, which is the condition required for the
commutativity approximation in Eq.~\eqref{eq:dc_expand} to be tight.

\textbf{Refocus DC stability.}
For each block, the shift-and-sum operator is applied at a set of
test depths
$\mathcal{A} = \{-1.0, -0.5, 0.0, 0.3, 0.5, 0.7, 1.0, 1.5, 2.0\}$
and the block DC in each rendered image is recorded. The refocus
stability score captures how little the block DC changes across these
depths:
\begin{equation}
    c_{ij}^{\alpha} = \frac{1}{1 + \mathrm{std}\!\left(\left\{
        \overline{I_\alpha^{(i,j)}}
    \right\}_{\alpha \in \mathcal{A}}\right)}.
    \label{eq:alpha_score}
\end{equation}
This score directly quantifies the degree to which the DC
commutativity property holds empirically for each candidate block
across the full operational range of focal depths.

\textbf{Joint score.}
Both scores are normalised to $[0,1]$ and combined with weight
$\lambda \in [0,1]$:
\begin{equation}
    c_{ij} = (1-\lambda)\,\tilde{c}_{ij}^{\mathrm{cv}}
           + \lambda\,\tilde{c}_{ij}^{\alpha},
    \label{eq:joint}
\end{equation}
where $\tilde{\cdot}$ denotes min-max normalisation over all
candidate blocks. The weight $\lambda = 0.65$ is used throughout,
reflecting the greater importance of refocus stability for Case~B
performance, as confirmed by the ablation in
Section~\ref{sec:ablation}.

The top-$K$ blocks by joint score form the block map
$\mathcal{B} = \{(i_1,j_1),\ldots,(i_K,j_K)\}$, where $K$ is the
total number of encoded bits. Two additional filters are applied
before ranking. A \emph{border validity mask} excludes blocks whose
spatial extent would overlap the BORDER\_CONSTANT padding strip
introduced during warp-based refocusing; the strip width is
$\lceil \max_{u,v,\alpha}|\alpha(u-u_c)| \rceil + 2$ pixels. A
\emph{headroom mask} excludes blocks in which any pixel is within
$0.75\Delta + 1$ of the clipping boundaries $\{0, 255\}$, preventing
the DC shift applied at Stage~3 from saturating and causing bit
errors that the BCH decoder cannot correct.
\subsection{Stage 3: BCH Encoding and Key-Based Scrambling}

The watermark is a binary matrix $W \in \{0,1\}^{16 \times 16}$, giving
a payload of $N = 256$ bits. To improve robustness against bit errors
during extraction, the flattened watermark bit vector $\mathbf{w}$ is
encoded using a BCH error-correcting code. The BCH(63,30) codec processes
the payload in chunks of 30 data bits, each producing a 63-bit codeword:
\begin{equation}
\begin{aligned}
\mathbf{w}_e &= \mathrm{BCH\_Encode}(\mathbf{w})
\;\in\; \{0,1\}^K, \\
K &= \left\lceil \frac{N}{30} \right\rceil \times 63 = 567.
\end{aligned}
\end{equation}

The BCH(63,30) code corrects up to 6 bit errors per 63-bit codeword.
These 567 bits are then pseudo-randomly permuted using a shared 32-byte
secret key $\kappa$:
\begin{equation}
    \mathbf{w}_s = \mathrm{Permute}(\mathbf{w}_e,\; \kappa)
\end{equation}

The permutation is generated by seeding a reproducible random number
generator with the byte representation of $\kappa$. Without knowledge
of $\kappa$, an adversary cannot determine the mapping between bits and
spatial blocks, which provides a basic security guarantee against targeted
bit manipulation.

\subsection{Stage 4: DC-QIM Embedding}
\label{sec:dcqim}
\label{sec:embed}

The core embedding step uses Quantization Index Modulation (QIM) on the
DC coefficient (block mean) of each selected block, applied identically
across all $U \times V$ SAI views.

\textbf{DC Commutativity Lemma.}
The shift-and-sum refocused image at depth $\alpha$ is:
\begin{equation}
    I_\alpha(s,t) = \frac{1}{UV}\sum_{u,v}
    Y_{u,v}\!\bigl(s + \alpha(u-u_c),\; t + \alpha(v-v_c)\bigr).
    \label{eq:refocus_op}
\end{equation}
For a block $B_{ij}$ at grid position $(i,j)$, the mean of the
corresponding block in the refocused image expands as:
\begin{equation}
\begin{aligned}
\overline{I_\alpha^{(i,j)}}
&= \frac{1}{B^2}\sum_{(s,t)\in B_{ij}} I_\alpha(s,t) \\
&= \frac{1}{UV}\sum_{u,v}
   \frac{1}{B^2}\sum_{(s,t)\in B_{ij}}
   Y_{u,v}\!\bigl(s+\alpha(u-u_c),\\
&\qquad t+\alpha(v-v_c)\bigr).
\end{aligned}
\label{eq:dc_expand}
\end{equation}
When block $B_{ij}$ is fully visible in every view at depth
$\alpha$---enforced by the border validity mask in
Stage~2---the shifted block overlaps the same scene content,
so the inner sum approximates $\overline{Y_{u,v}^{(i,j)}}$
with error governed by within-block spatial gradients.
If, additionally, the block DC is uniform across all views,
i.e., $\overline{Y_{u,v}^{(i,j)}} = \mu_{ij}$ for all
$(u,v)$, then Eq.~\eqref{eq:dc_expand} reduces exactly to:
\begin{equation}
    \overline{I_\alpha^{(i,j)}} = \frac{1}{UV}\sum_{u,v}\mu_{ij}
    = \mu_{ij},
    \qquad \forall\,\alpha.
    \label{eq:dc_commute}
\end{equation}
This is the DC Commutativity property: a uniform shift
$\delta_{ij}$ applied to block $B_{ij}$ across \emph{all}
$UV$ SAI views produces an identical shift in the refocused
block mean at any depth $\alpha$, making QIM decisions taken
in the SAI domain directly transferable to any 2D rendered
output.

Two conditions govern how tightly
Eq.~\eqref{eq:dc_commute} holds in practice. First, the
block must remain fully interior at all operational depths,
which the border validity mask in Stage~2 enforces. Second,
the block DC must be stable across views and across depths,
which the joint score $c_{ij}$ in Eq.~\eqref{eq:joint}
directly quantifies: blocks with high $c_{ij}$ are precisely
those for which cross-view uniformity is best satisfied.
The block map $\mathcal{B}$ therefore does not merely
select high-capacity regions---it selects regions where the
theoretical guarantee underlying the entire scheme is
tightest, which is why removing it degrades Case~B BCR by
up to 0.26 (Table~\ref{tab:ablation}).

\textbf{QIM Rule.} For each bit index $k$ and corresponding block
$(i_k,j_k) \in \mathcal{B}$, the mean DC of the block across all views
is computed from the \emph{original} (unmodified) host:
\begin{equation}
    \mu_k = \frac{1}{UV \cdot B^2}\sum_{u,v}
    \sum_{(s,t) \in B_{i_k j_k}} Y_{u,v}(s,t)
\end{equation}

The QIM target value is then computed as:
\begin{equation}
    \mu_k^* = \left(\left\lfloor \frac{\mu_k}{\Delta} \right\rfloor
    + \phi(w_s[k])\right) \cdot \Delta
\end{equation}
\begin{equation}
    \phi(b) = \begin{cases} 0.75 & \text{if } b = 1 \\ 0.25 & \text{if }
    b = 0 \end{cases}
\end{equation}

where $\Delta$ is the quantisation step size. The DC shift required is:
\begin{equation}
    \delta_k = \mu_k^* - \mu_k
\end{equation}

This shift is applied uniformly to all pixels in the block, across all
SAI views simultaneously:
\begin{equation}
    Y_{u,v}^{wm}(s,t) = Y_{u,v}(s,t) + \delta_k,
    \quad \forall\, (u,v),\; (s,t) \in B_{i_k j_k}
\end{equation}

Critically, the DC is computed from the original host for all blocks, not
from the progressively modified watermarked signal. This ensures that
the embedding of one block does not affect the DC estimate for any
subsequent block, eliminating inter-block crosstalk.

After all bits are embedded, the watermarked luminance $\mathbf{Y}^{wm}$
is clipped to $[0, 255]$ and converted back to integer representation
using round-to-nearest before uint8 conversion. Truncation without
rounding can shift block means enough to cross the QIM decision boundary
and produce non-zero BER even under no attack; rounding prevents this.

\begin{figure*}[t]
    \centering
    \includegraphics[width=\textwidth]{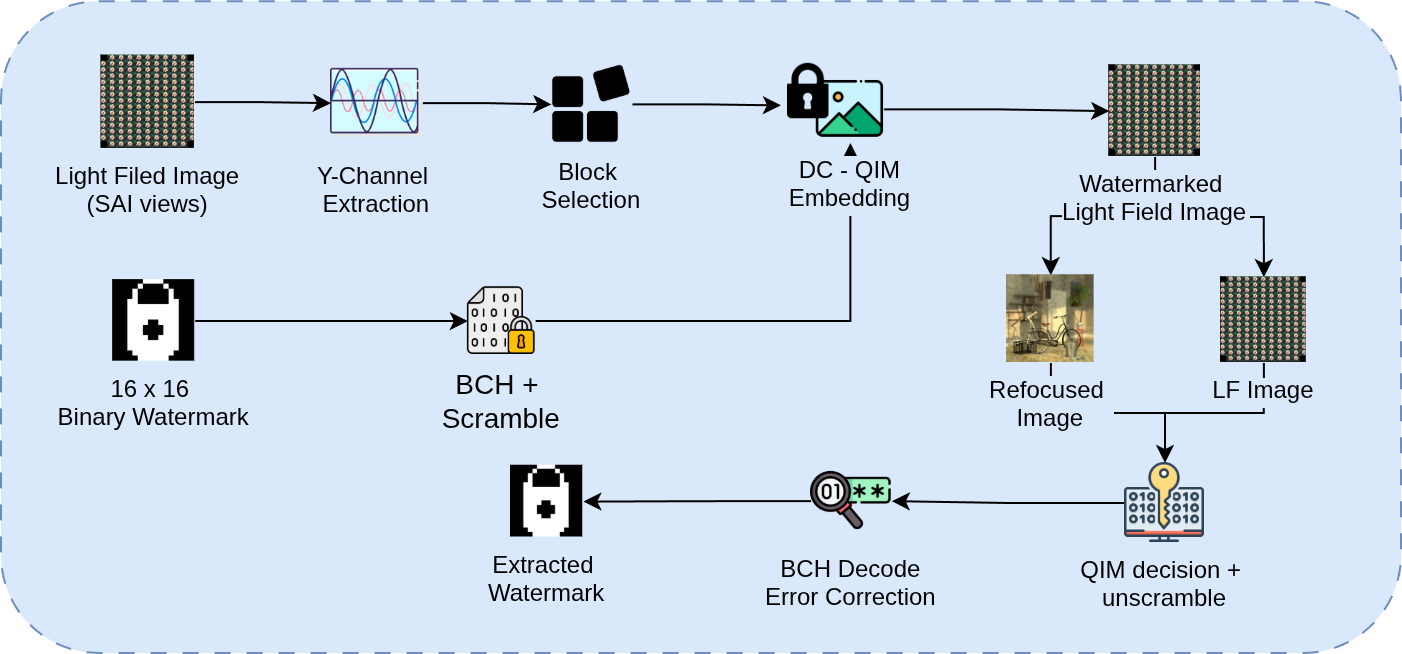}
    \caption{Overall architecture of the proposed refocus-consistent watermarking framework.}
    \label{fig:fl_arch}
\end{figure*}

\begin{algorithm}[t]
\caption{DC-QIM Watermark Embedding in the SAI Domain}
\label{alg:embed}
\textbf{Input:} LF luminance $\mathbf{Y}$, scrambled bits $\mathbf{w}_s$,
block map $\mathcal{B}$, step $\Delta$, block size $B$\\
\textbf{Output:} Watermarked luminance $\mathbf{Y}^{wm}$, shift map
$\mathcal{D}$
\begin{algorithmic}[1]
\State $\mathbf{Y}^{wm} \gets \mathbf{Y}.\mathrm{copy}()$
\For{each bit $k = 1$ to $K$, block $(i_k, j_k) \in \mathcal{B}$}
    \State $\mu_k \gets \mathrm{mean}(\mathbf{Y}[:,:,i_kB:(i_k\!+\!1)B,
           j_kB:(j_k\!+\!1)B])$
    \Comment{mean over all views and all block pixels, from original host}
    \State $q \gets \lfloor \mu_k / \Delta \rfloor$
    \State $\phi \gets 0.75$ if $w_s[k]=1$ else $0.25$
    \State $\delta_k \gets (q + \phi)\cdot\Delta - \mu_k$
    \State $\mathbf{Y}^{wm}[:,:,i_kB\!:\!(i_k\!+\!1)B,
           j_kB\!:\!(j_k\!+\!1)B]\ \mathrel{+}=\ \delta_k$
    \State $\mathcal{D}[(i_k,j_k)] \gets \delta_k$
\EndFor
\State $\mathbf{Y}^{wm} \gets \mathrm{clip}(\mathbf{Y}^{wm}, 0, 255)$
\State \Return $\mathbf{Y}^{wm}$, $\mathcal{D}$
\end{algorithmic}
\end{algorithm}

\subsection{Stage 5: LF Reconstruction and Side Information}

The watermarked RGB LF is reconstructed by merging the modified luminance
$\mathbf{Y}^{wm}$ with the unchanged chrominance channels and converting
back to RGB:
\begin{equation}
    I_{u,v}^{wm} = \mathrm{YCbCr2RGB}\!\left(Y_{u,v}^{wm},\,
    C_{b,u,v},\, C_{r,u,v}\right)
\end{equation}

To support optional lossless recovery of the original LF, a side
information bundle is stored securely by the content owner:
\begin{equation}
    \mathcal{S} = \{\mathcal{B},\; \mathcal{D},\; \Delta,\; B,\; \kappa,\;
    h_{\mathrm{orig}},\; h_{\mathrm{rt}}\}
\end{equation}

where $h_{\mathrm{orig}}$ is the SHA-256 hash of the original RGB LF and
$h_{\mathrm{rt}}$ is the SHA-256 hash after a single RGB$\leftrightarrow$YCbCr
round-trip (needed because OpenCV's integer colour conversion is not
bit-invertible). Recovery is performed by subtracting the stored shifts
from $\mathbf{Y}^{wm}$ directly, keeping the original chrominance channels
fixed throughout---re-deriving chrominance from the watermarked RGB would
introduce additional rounding errors that prevent bit-exact recovery even
versus the round-trip baseline.

\subsection{Stage 6: Watermark Extraction}

Two extraction cases are defined, differing only in the input used.

\textbf{Case A --- Stored LF.} The watermark is extracted directly from
the stored watermarked SAI stack $\mathbf{Y}^{wm}$. For each block
$(i_k,j_k)$:
\begin{equation}
    \hat{\mu}_k = \mathrm{mean}(\mathbf{Y}^{wm}[:,:,i_kB\!:\!(i_k+1)B,
    j_kB\!:\!(j_k+1)B])
\end{equation}

\textbf{Case B --- Refocused Rendering.} The content consumer refocuses
the watermarked LF to some depth $\alpha$ using shift-and-sum on the
luminance stack $\mathbf{Y}^{wm}$ directly (not on the RGB stack),
producing a 2D luma image $I_\alpha^{wm}$. Refocusing the Y channel
directly ensures that the block DC statistic used during extraction
matches the DC-QIM carrier embedded in Y, since converting an RGB-domain
refocused image back to Y mixes channel information during the warp
interpolation step. The block mean is then computed from this single
image:
\begin{equation}
    \hat{\mu}_k = \mathrm{mean}(I_\alpha^{wm}[i_kB\!:\!(i_k+1)B,
    j_kB\!:\!(j_k+1)B])
\end{equation}

In both cases, the same QIM decision rule recovers the scrambled bit:
\begin{equation}
    \hat{w}_s[k] = \mathrm{round}\!\left(\frac{\hat{\mu}_k}{\Delta}
    \right) \bmod 2
\end{equation}

or equivalently, the bit is 1 if $(\hat{\mu}_k / \Delta) \bmod 1 \geq 0.5$,
and 0 otherwise.

The recovered scrambled bits are then inverse-permuted using $\kappa$ and
BCH-decoded to recover the original watermark:
\begin{equation}
    \hat{\mathbf{w}} = \mathrm{BCH\_Decode}\!\left(
    \mathrm{InvPermute}(\hat{\mathbf{w}}_s,\; \kappa)\right)
\end{equation}

\begin{algorithm}[t]
\caption{Watermark Extraction (Case A and Case B)}
\label{alg:extract}
\textbf{Input:} Watermarked signal (SAI stack $\mathbf{Y}^{wm}$ for Case~A,
or refocused luma image $I_\alpha^{wm}$ for Case~B), block map $\mathcal{B}$,
step $\Delta$, block size $B$, key $\kappa$, ECC mode\\
\textbf{Output:} Recovered watermark $\hat{W}$
\begin{algorithmic}[1]
\For{each bit $k = 1$ to $K$, block $(i_k,j_k) \in \mathcal{B}$}
    \State Compute $\hat{\mu}_k$ from appropriate input domain
    \State $\hat{w}_s[k] \gets \lfloor \hat{\mu}_k / \Delta \rfloor
           \bmod 2$
\EndFor
\State $\hat{\mathbf{w}}_e \gets \mathrm{InvPermute}(\hat{\mathbf{w}}_s,
       \; \kappa)$
\State $\hat{\mathbf{w}} \gets \mathrm{BCH\_Decode}(\hat{\mathbf{w}}_e)$
\State \Return $\hat{W} = \hat{\mathbf{w}}.\mathrm{reshape}(16, 16)$
\end{algorithmic}
\end{algorithm}

\begin{algorithm}[t]
\caption{Full End-to-End LF Watermarking Pipeline}
\label{alg:pipeline}
\textbf{Input:} LF $\mathcal{L}$, watermark $W$, key $\kappa$, $\Delta$,
$B$\\
\textbf{Output:} Watermarked LF $\mathcal{L}^{wm}$, side info
$\mathcal{S}$
\begin{algorithmic}[1]
\State \textbf{Stage 1:} Extract $\mathbf{Y},\mathbf{C}_b,\mathbf{C}_r$
       from $\mathcal{L}$
\State \textbf{Stage 2:} Compute cross-view consistency map $c^{\mathrm{cv}}$
       and refocus DC stability map $c^{\alpha}$; form joint score $c$;
       apply border validity mask; select block map $\mathcal{B}$
       (top-$K$ by joint score)
\State \textbf{Stage 3:} $\mathbf{w}_e \gets \mathrm{BCH\_Encode}(W)$;
       $\mathbf{w}_s \gets \mathrm{Permute}(\mathbf{w}_e, \kappa)$
\State \textbf{Stage 4:} $\mathbf{Y}^{wm}, \mathcal{D} \gets
       \mathrm{DC\text{-}QIM\_Embed}(\mathbf{Y}, \mathbf{w}_s, \mathcal{B},
       \Delta, B)$
\State \textbf{Stage 5:} Reconstruct $\mathcal{L}^{wm}$ from
       $\mathbf{Y}^{wm},\mathbf{C}_b,\mathbf{C}_r$; save $\mathcal{S}$
\State \textbf{Stage 6:} Extract via Case~A (from $\mathbf{Y}^{wm}$) or
       Case~B (from $I_\alpha^{wm}$ at any depth $\alpha$)
\end{algorithmic}
\end{algorithm}

\section{Experimental Results}
\label{sec:experiments}

\subsection{Dataset and Parameters}

Experiments were conducted on the 4D Light Field Benchmark Dataset,
which consists of $U \times V = 9 \times 9 = 81$ SAI views, each at a
spatial resolution of $S \times T = 512 \times 512$ pixels. The watermark
is a $16 \times 16$ binary pattern (256 payload bits), loaded from a
pre-defined binary PNG image. After BCH(63,30) encoding,
$K = \lceil 256 / 30 \rceil \times 63 = 9 \times 63 = 567$ bits are
embedded. The quantisation step was set to $\Delta = 9.0$ and the block
size to $B = 16$ pixels, yielding a $32 \times 32$ grid of 1024 candidate
blocks, of which 900 pass the border validity mask and 567 are selected
by the joint score. The secret key $\kappa$ is a 32-byte value used to
seed a reproducible permutation. The refocus stability map is computed over
$|\mathcal{A}| = 9$ test depths spanning $\alpha \in [-1.0, 2.0]$,
and border exclusion is applied for $|\alpha| \leq 1.0$.
All reported numbers were generated with the authors' Python reference
implementation (\texttt{LF\_Watermarking\_Pipeline.ipynb}).

Imperceptibility is measured by PSNR and SSIM computed on the luminance
channel, averaged over all 81 views. Watermark recovery is quantified by
three metrics: Bit Correct Rate (BCR), Normalised Cross-Correlation (NCC),
and Bit Error Rate (BER), defined as:
\begin{equation}
    \mathrm{BCR} = \frac{1}{N}\sum_{i=1}^N \mathbf{1}[\hat{w}_i = w_i]
\end{equation}
\begin{equation}
    \mathrm{NCC} = \frac{\sum_{i,j} W(i,j)\hat{W}(i,j)}
    {\sqrt{\sum_{i,j}W(i,j)^2 \cdot \sum_{i,j}\hat{W}(i,j)^2}}
\end{equation}
\begin{equation}
    \mathrm{BER} = \frac{1}{N}\sum_{i=1}^N (w_i \oplus \hat{w}_i)
    = 1 - \mathrm{BCR}
\end{equation}

\subsection{Baseline Imperceptibility and Extraction}

Table~\ref{tab:baseline} reports baseline performance under no attack.
The DC shifts applied across 567 blocks have a mean of $-0.293$
and a maximum absolute shift of $6.729$, confirming that
the embedding distortion is small and balanced. The average PSNR across
all 81 views is 40.27\,dB, exceeding the 40\,dB target, and SSIM is
0.9924, exceeding the 0.99 target.

\begin{table}[h]
\centering
\caption{Baseline Performance (No Attack)}
\label{tab:baseline}
\begin{tabular}{lc}
\toprule
Metric & Value \\
\midrule
PSNR (Y channel, avg.\ 81 views) & 40.27 dB \\
SSIM (Y channel, avg.\ 81 views) & 0.9924 \\
DC shift mean & $-0.293$ \\
DC shift max $|\delta|$ & $6.729$ \\
Blocks selected / valid candidates & 567 / 736 \\
\midrule
Case A --- BCR & 1.0000 \\
Case A --- NCC & 1.0000 \\
Case A --- BER & 0.0000 \\
\midrule
Case B, on-grid $\alpha=0.5$ --- BCR & 0.9727 \\
Case B, on-grid $\alpha=0.5$ --- NCC & 0.9453 \\
Case B, on-grid $\alpha=0.5$ --- BER & 0.0273 \\
\midrule
Case B, off-grid $\alpha=0.3$ --- BCR & 1.0000 \\
Case B, off-grid $\alpha=0.3$ --- NCC & 1.0000 \\
Case B, off-grid $\alpha=0.3$ --- BER & 0.0000 \\
\bottomrule
\end{tabular}
\end{table}

Case~A achieves perfect extraction with BER\,=\,0.0, confirming that the
QIM embedding and BCH decoding are fully consistent when the stored LF
is used directly. Case~B at the off-grid depth $\alpha=0.3$ also achieves
perfect extraction with BCR\,=\,1.0000, demonstrating that the DC
commutativity property holds exactly in practice when a suitably stable
refocus depth is selected. Case~B at the on-grid depth $\alpha=0.5$
performs slightly worse (BCR\,=\,0.9727), which arises because on-grid
refocusing applies integer pixel shifts that can introduce rounding
artefacts near block boundaries.

\begin{figure}[h]
    \centering
    \includegraphics[width=\linewidth]{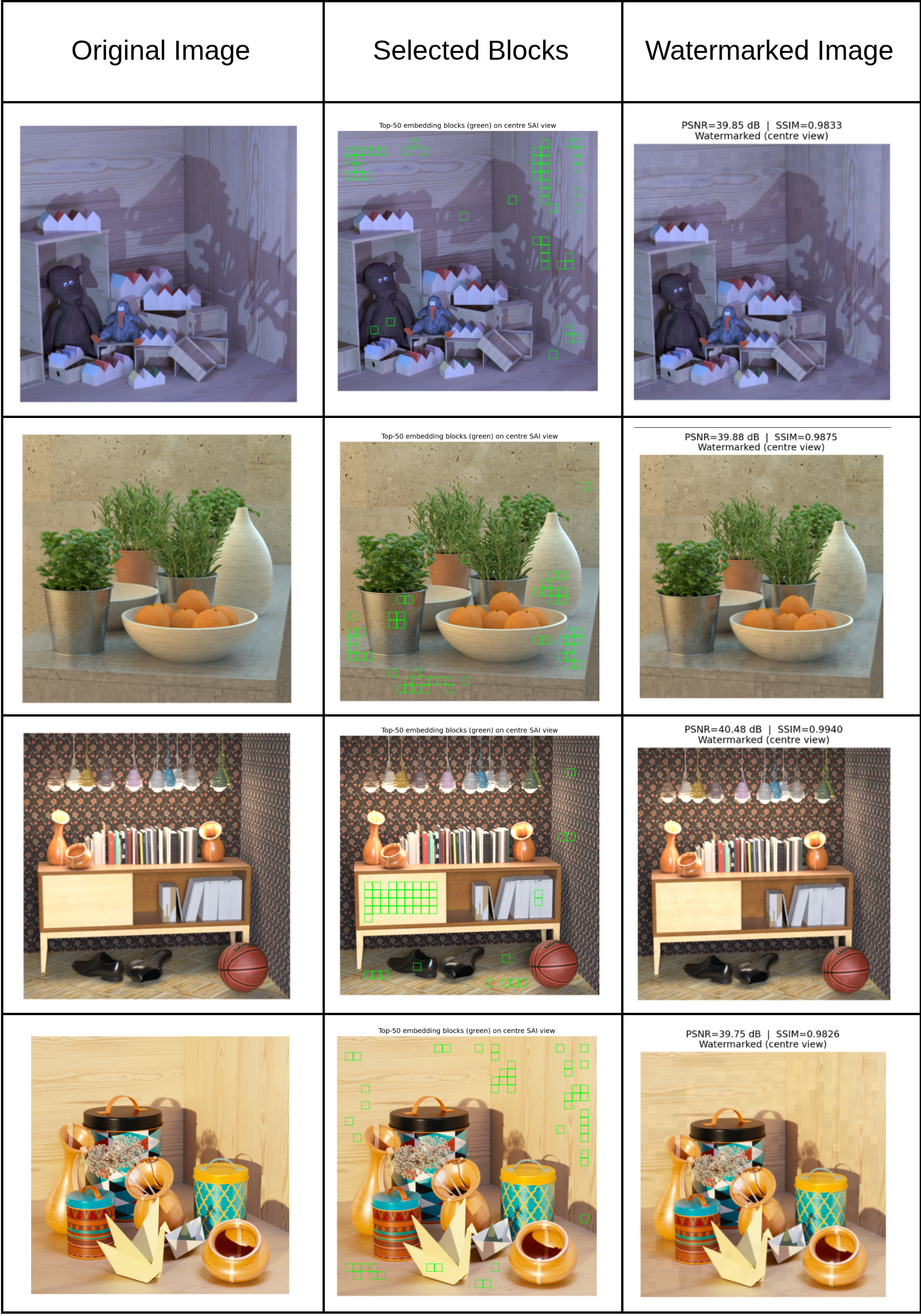}
    \caption{Comparison between original and watermarked images.}
    \label{fig:comparison_table}
\end{figure}

\subsection{Effect of Refocus Depth on Extraction}

Table~\ref{tab:depth} shows BCR as a function of the refocus depth
parameter $\alpha$, ranging from far behind the scene ($\alpha=-1.0$)
to far in front ($\alpha=2.0$). The best extraction is obtained at
$\alpha=0.0$ and $\alpha=0.3$, both achieving BCR\,=\,1.0.
Off-grid depths near the scene (small $|\alpha|$) generally perform
better than large depths, because at large depths the block boundaries in
different views are significantly misaligned, reducing the accuracy of the
DC estimate in the refocused image.

\begin{table}[h]
\centering
\caption{Case B Extraction vs. Refocus Depth}
\label{tab:depth}
\begin{tabular}{cccccc}
\toprule
$\alpha$ & Grid & BCR & NCC & BER \\
\midrule
$-1.0$ & off & 0.8203 & 0.6406 & 0.1797 \\
$-0.5$ & off & 0.9805 & 0.9609 & 0.0195 \\
$ 0.0$ & off & 1.0000 & 1.0000 & 0.0000 \\
$ 0.3$ & off & 1.0000 & 1.0000 & 0.0000 \\
$ 0.5$ & on  & 0.9727 & 0.9453 & 0.0273 \\
$ 0.7$ & off & 0.9258 & 0.8516 & 0.0742 \\
$ 1.0$ & on  & 0.7930 & 0.5859 & 0.2070 \\
$ 1.5$ & off & 0.6250 & 0.2500 & 0.3750 \\
$ 2.0$ & off & 0.5469 & 0.0937 & 0.4531 \\
\bottomrule
\end{tabular}
\end{table}

\subsection{Robustness Against Attacks (Case B)}

Table~\ref{tab:attacks} presents robustness results for Case~B
extraction (off-grid, $\alpha=0.3$) under a comprehensive set of
signal processing and geometric attacks applied to the rendered 2D
output.

\begin{table}[h]
\centering
\caption{Robustness Against Attacks, Case B ($\alpha=0.3$, off-grid)}
\label{tab:attacks}
\begin{tabular}{lccc}
\toprule
Attack & BCR & NCC & BER \\
\midrule
No attack         & 1.0000 & 1.0000 & 0.0000 \\
\midrule
JPEG QF=70        & 0.9961 & 0.9922 & 0.0039 \\
JPEG QF=50        & 0.9961 & 0.9922 & 0.0039 \\
JPEG QF=30        & 0.9844 & 0.9687 & 0.0156 \\
\midrule
Gaussian blur $\sigma=1$ & 0.9883 & 0.9766 & 0.0117 \\
Gaussian blur $\sigma=2$ & 0.9336 & 0.8672 & 0.0664 \\
Gaussian blur $\sigma=3$ & 0.7969 & 0.5937 & 0.2031 \\
\midrule
Gaussian noise $\sigma=10$ & 0.9648 & 0.9297 & 0.0352 \\
Gaussian noise $\sigma=20$ & 0.8555 & 0.7109 & 0.1445 \\
Gaussian noise $\sigma=30$ & 0.7617 & 0.5234 & 0.2383 \\
\midrule
Salt \& pepper $d=0.01$ & 0.9453 & 0.8906 & 0.0547 \\
Salt \& pepper $d=0.05$ & 0.6562 & 0.3125 & 0.3438 \\
\midrule
Rotation $5^\circ$  & 0.5273 & 0.0547 & 0.4727 \\
Rotation $15^\circ$ & 0.5664 & 0.1328 & 0.4336 \\
Rotation $45^\circ$ & 0.4961 & $-0.0078$ & 0.5039 \\
\midrule
Scale $\times 0.75$ & 0.9883 & 0.9766 & 0.0117 \\
Scale $\times 1.5$  & 0.9961 & 0.9922 & 0.0039 \\
\midrule
Crop 1/4 (centre)  & 0.8320 & 0.6641 & 0.1680 \\
Crop 1/8 (centre)  & 0.9180 & 0.8359 & 0.0820 \\
\bottomrule
\end{tabular}
\end{table}

Several observations are worth noting. First, JPEG compression at quality
70 and above degrades BCR by less than 0.004, confirming that the DC
coefficient (block mean) is preserved well under lossy compression.
At QF\,=\,30, BCR remains above 0.98, which is a very strong result for
such aggressive compression. Second, scaling attacks ($\times 0.75$ and
$\times 1.5$) are handled well because scaling changes spatial frequency
content but not block means when blocks are realigned after rescaling.
Third, the scheme is most vulnerable to rotation, which misaligns block
boundaries between the embedded pattern and the extraction grid, causing
BCR to drop below 0.57 at $5^\circ$ and close to chance at $45^\circ$.
Fourth, strong Gaussian noise ($\sigma=30$) and heavy salt-and-pepper
noise ($d=0.05$) degrade the extractor because individual pixel
perturbations accumulate and corrupt the block mean.

\subsection{Ablation Study}
\label{sec:ablation}

Table~\ref{tab:ablation} reports the effect of removing or changing each
component of the framework, with PSNR and BCR reported for all three
extraction scenarios.

\begin{table}[h]
\centering
\caption{Ablation Study --- Effect of Each Component}
\label{tab:ablation}
\begin{tabular}{lcccc}
\toprule
Condition & PSNR & BCR-A & BCR-B & BCR-B \\
 & (dB) & & (on) & (off) \\
\midrule
Full method        & 40.27 & 1.0000 & 0.9727 & 1.0000 \\
No consistency map & 40.07 & 1.0000 & 0.7109 & 0.8281 \\
No ECC             & 43.70 & 1.0000 & 0.9961 & 1.0000 \\
$\Delta = 4$       & 47.42 & 1.0000 & 0.8047 & 0.9297 \\
$\Delta = 16$      & 34.82 & 1.0000 & 0.9961 & 1.0000 \\
\bottomrule
\end{tabular}
\end{table}

Removing the joint block-selection map (replacing it with random block
selection) reduces Case~B BCR by approximately 0.26 on-grid and 0.17
off-grid, confirming that the combined cross-view consistency and refocus
stability criterion is important for reliable Case~B extraction. Removing
BCH ECC (embedding the raw 256-bit watermark directly in 256 blocks)
raises PSNR by 3.4\,dB (fewer blocks modified) while maintaining strong
Case~B BCR because the fewer, less-perturbed blocks happen to be highly
consistent. However, without ECC there is no error-correction capability
for future attacks. The quantisation step $\Delta$ controls the fundamental
imperceptibility--robustness trade-off: $\Delta=4$ gives excellent PSNR
(47.42\,dB) but reduced Case~B on-grid BCR (0.80) because the embedding
amplitude is too small to survive the refocusing integration;
$\Delta=16$ gives strong BCR (1.0 off-grid) but reduces PSNR to 34.82\,dB,
which is below the 40\,dB perceptibility threshold.

\subsection{Delta Parameter Sweep}

To identify the best $\Delta$ subject to the PSNR constraint, a sweep
over $\Delta \in \{8.0, 8.5, 9.0, 9.5, 10.0\}$ is reported in
Table~\ref{tab:delta}.

\begin{table}[h]
\centering
\caption{Delta Sweep (PSNR $\geq 40$\,dB constraint)}
\label{tab:delta}
\begin{tabular}{lcccc}
\toprule
$\Delta$ & PSNR (dB) & BCR-A & BCR-B-on & BCR-B-off \\
\midrule
8.0  & 40.64 & 1.0000 & 0.9609 & 0.9961 \\
8.5  & 40.29 & 1.0000 & 0.9570 & 1.0000 \\
9.0  & 40.27 & 1.0000 & 0.9727 & 1.0000 \\
9.5  & 39.21 & 1.0000 & 0.9648 & 0.9961 \\
10.0 & 39.25 & 1.0000 & 0.9805 & 1.0000 \\
\bottomrule
\end{tabular}
\end{table}

Both $\Delta=8.5$ and $\Delta=9.0$ achieve perfect BCR-B-off\,=\,1.0000
while satisfying the PSNR\,$\geq 40$\,dB constraint, with PSNR values of
40.29\,dB and 40.27\,dB respectively. The value $\Delta=9.0$ was adopted
as the primary operating point, providing a slightly stronger embedding
amplitude that improves on-grid BCR (0.9727 vs.\ 0.9570) at a negligible
cost to PSNR. Values of $\Delta \geq 9.5$ fall below the 40\,dB threshold
and are not considered.

\subsection{Reversibility Analysis}

The proposed framework supports \emph{conditional reversibility}: given
the side information bundle $\mathcal{S}$, the embedded DC shifts
$\mathcal{D}$ can be subtracted directly from the watermarked luminance
$\mathbf{Y}^{wm}$, and the result merged with the original chrominance
channels to reconstruct the LF.

To understand the recovery baseline, note that the entire pipeline
operates in the YCbCr colour space. Converting from RGB to YCbCr and
back introduces small, unavoidable integer rounding artefacts --- this
single forward-and-back conversion is called the \emph{RGB round-trip}.
The round-trip baseline is therefore the LF after one such conversion
cycle applied to the original content, which represents the minimum
achievable deviation even without any watermarking. Recovery is verified
against this baseline, not against the raw RGB bytes, because the
embedding process itself introduces no additional rounding beyond what
the colour-space conversion already causes.

Table~\ref{tab:reversibility} confirms that recovery is numerically
exact relative to the round-trip baseline.

\begin{table}[h]
\centering
\caption{Reversibility Verification (vs.\ RGB Round-Trip Baseline)}
\label{tab:reversibility}
\begin{tabular}{lc}
\toprule
Metric & Value \\
\midrule
SHA-256 match vs.\ RGB round-trip baseline & \textbf{True} \\
MSE vs.\ RGB round-trip baseline & \textbf{0.000000} \\
Hamming distance vs.\ RGB round-trip baseline & \textbf{0} \\
\bottomrule
\end{tabular}
\end{table}

The MSE is exactly zero and the SHA-256 hash matches perfectly,
confirming that the watermarking and un-watermarking steps themselves
introduce zero distortion. The framework is therefore \emph{conditionally
reversible} within the precision of the employed colour-space
representation.

\section{Conclusion}

This paper presented a refocus-consistent watermarking framework for
light-field images. The key contribution is the formal exploitation of
DC commutativity with the shift-and-sum refocusing operator: by embedding
a QIM-based watermark in the block DC (mean luminance) of all SAI views
simultaneously, the watermark is automatically preserved in any 2D
rendered output at an arbitrary focal depth. A joint block-selection
criterion combining cross-view DC consistency with refocus DC stability
across multiple test depths guides block selection, BCH error-correction
coding provides strong robustness, and key-based bit scrambling using a
32-byte secret key provides basic security. Optional lossless
reversibility is supported through stored side information, with recovery
performed by undoing the stored Y-channel shifts while keeping the
original chrominance channels fixed.

Experiments demonstrated PSNR of 40.27\,dB and SSIM of 0.9924, perfect
Case~A extraction (BER\,=\,0), and perfect BCR of 1.0000 from an
off-grid refocused rendering at $\alpha=0.3$ without attack.
The framework survives JPEG compression at QF\,$\geq$\,30 with BCR above
0.98, moderate Gaussian noise, and scaling, while being sensitive to large
rotations and heavy noise that corrupt block DC estimates. Recovery
analysis confirmed that the watermarking steps themselves introduce
zero distortion relative to the RGB round-trip baseline. Future work will
address rotation robustness through geometric normalisation, investigate
adaptive block selection to improve Case~B performance across a wider range
of depths, and explore fully invertible colour-space transforms --- such
as the JPEG\,2000 Reversible Colour Transform --- to achieve true
pixel-exact reversibility relative to the raw RGB original.


\end{document}